# 27 Years of Robofest: Design Principles and an AI-Era Framework for Pre-College Autonomous Robotics Competitions

Chan-Jin Chung
Math & Computer Science Dept.
Lawrence Technological University
Southfield, Michigan, USA
cchung@LTU.edu

Joshua Siegel
Department of Computer Science and Engineering
Michigan State University
East Lansing, Michigan, USA
jsiegel@msu.edu

Shannan Palonis
College of Arts Sciences
Lawrence Technological University
Southfield, MI, USA
spalonis@LTU.edu

Elmer Santos
Math & Computer Science Dept.
Lawrence Technological University
Southfield, MI, USA
esantos@LTU.edu

Vijay John
Math & Computer Science Dept.
Lawrence Technological University
Southfield, MI, USA
vjohn@LTU.edu

Christopher Cartwright
Math & Computer Science Dept.
Lawrence Technological University
Southfield, MI, USA
ccartwrig@ltu.edu

***Abstract*—Autonomous robotics competitions provide a setting in which pre-college students integrate programming, sensing, control, mechanical design, and real-time problem solving. This paper examines 27 years (1999-2026) of program-level participation and assessment data from Robofest, an international pre-college robotics competition built around full robot autonomy, student self-efficacy and self-actualization, hardware and software agnosticism, unknown tasks revealed on the competition day, and complementary constrained and open-ended competition tracks providing students creative freedom and direction. We analyze longitudinal program trends in participation, robot platforms, programming environments, and annual student and coach assessments with particular attention paid to student attitudes towards STEM, career interest, and teamwork, creativity, and problem-solving outcomes. Results indicate consistently positive post-participation attitudes toward STEM and strong coach-reported development of problem-solving and collaborative skills. Measures associated with STEM career interest and preparedness are less consistent across years. Based on these findings and observed patterns of AI use among participating teams (specifically generative AI for code generation), we identify five durable competition design principles and propose a competition framework compatible with the forthcoming AI era. This framework draws upon computer vision, edge AI, embodied AI, simulation-to-real workflows, AI use disclosure, and responsible AI education. The study presents empirical observations and design recommendations for autonomous robotics competitions seeking to preserve authentic student learning while responsibly incorporating rapidly evolving AI capabilities.**

## I. INTRODUCTION AND BACKGROUND

The 27-year-old Robofest initiative [1]–[11] is an international pre-college autonomous robotics competition serving students in grades 4–12. Designed and hosted by Lawrence Technological University and supported in part by the IEEE Southeastern Michigan (SEM) Section / Robotics & Automation Society (SEM Chapter 14), Robofest operates on five foundational design principles: (1) 100% full autonomy rather than human teleoperation; (2) strict student-only design, programming, debugging, and demonstration; (3) platform, hardware, and language independence leveraging open-source, low-cost tools and robotics kits; (4) unknown tasks and factors (UTF) introduced on competition day to evaluate real-time problem-solving rather than pre-programmed execution; and (5) a balanced offering of constrained engineering challenges using fixed-rules (Game style) and open-ended creative invention categories (Exhibition style)—encompassing both technical STEM tracks and interdisciplinary Arts (STEAM)—tailored for beginner, intermediate, and advanced participants.

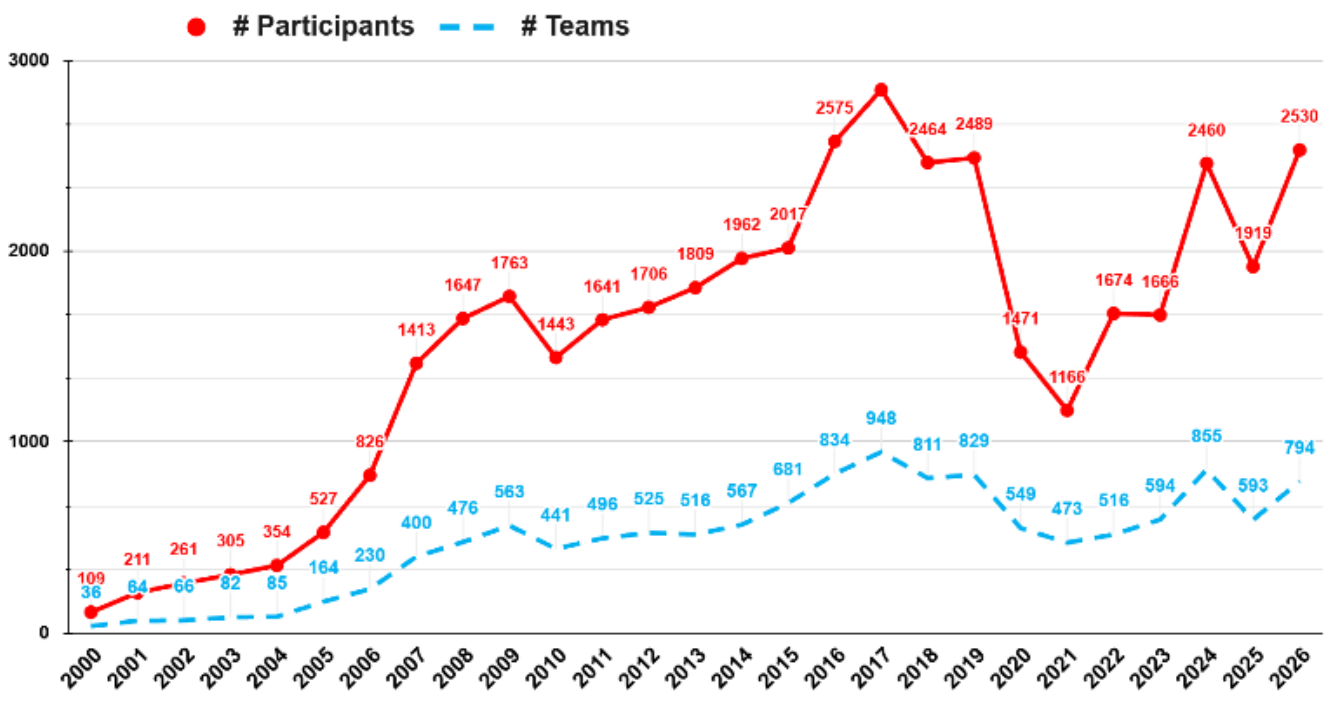

Fig. 1. Number of teams and students each year since the launch of Robofest

From its inception with 38 teams and 109 students during the 1999–2000 academic year, Robofest has grown into a global initiative that has served over 41,000 students, annually attracting more than 2,500 participants. To date, the program has been hosted across 18 U.S. states and over 35 countries (see Fig. 1 for annual team and student growth trajectories). Notably, Robofest was the only international robotics competition platform that maintained uninterrupted operations throughout the COVID-19 pandemic (see Fig. 1, 2020–2023). By rapidly pivoting to a synchronized online competition format as well as online mentoring materials, the program continuously provided pre-college students with authentic, uninterrupted access to autonomous STEM learning opportunities. The COVID-19 pandemic served as a rigorous stress test for Robofest's operational framework and delivery modalities. For comprehensive implementation details regarding fully remote instructional models, synchronous online competition protocols, and empirical participant outcomes during this era, readers are referred to [8].

The program's overarching pedagogical mission statement is threefold: (1) Generate excitement and interest among young people for Science, Technology, Engineering, Arts, and Mathematics (STEAM), AI and Computer Science, (2) Develop essential soft skills such as problem solving, critical thinking, creativity, communication, and teamwork, and (3) Prepare students to excel in higher education and technological careers.

This paper contributes a 27-year synthesis of program-level evidence, identifies durable autonomous-competition design principles, and proposes an AI-era framework intended to preserve authentic student learning. Specifically, this paper addresses three primary research questions: (1) To what extent does Robofest fulfill its foundational mission statement goals? This is comprehensively assessed in Section III-C; (2) What strategic, scalable frameworks should guide pre-college autonomous robotics competitions in the emerging AI era? This is discussed and outlined in Section IV; (3) Which core competition-design principles remain durable and effective as robotics technology, delivery modes, and student toolchains evolve to incorporate AI? This is answered in Section V.

## II. Methodology and Longitudinal Evidence

The Robofest demographic and participation data presented in this section were collected through the online team registration system. Annual survey participation was voluntary, and responses were anonymous. Additional data are available in the annual reports and assessment reports accessible online at [11].

### *A. Competition Categories*

Robofest’s competition structure employs a dual-track pedagogical model: fixed (closed-rule, task-constrained) challenges (e.g., Game, BottleSumo, Vision Centric Challenge, and Unknown Mission Challenge) alongside open-rule, unconstrained invention tracks (e.g., Exhibition, RoboParade, RoboArts, and RoboMed). While closed-rule events evaluate predefined engineering tasks and real-time algorithmic adaptation under dynamic environmental conditions, open-rule tracks foster systems integration, interdisciplinary creativity (STEAM), and authentic student initiative. Fig. 2 shows the ratio of Robofest closed-rule track (Game style) teams to open-ended track (Exhibition style) teams since 2005. In 2026, the distribution was 67% (closed-rule) and 33% (open-rule). Linear trendlines indicate a growing student preference for open-ended creative challenges, which aligns with our pedagogical objectives.

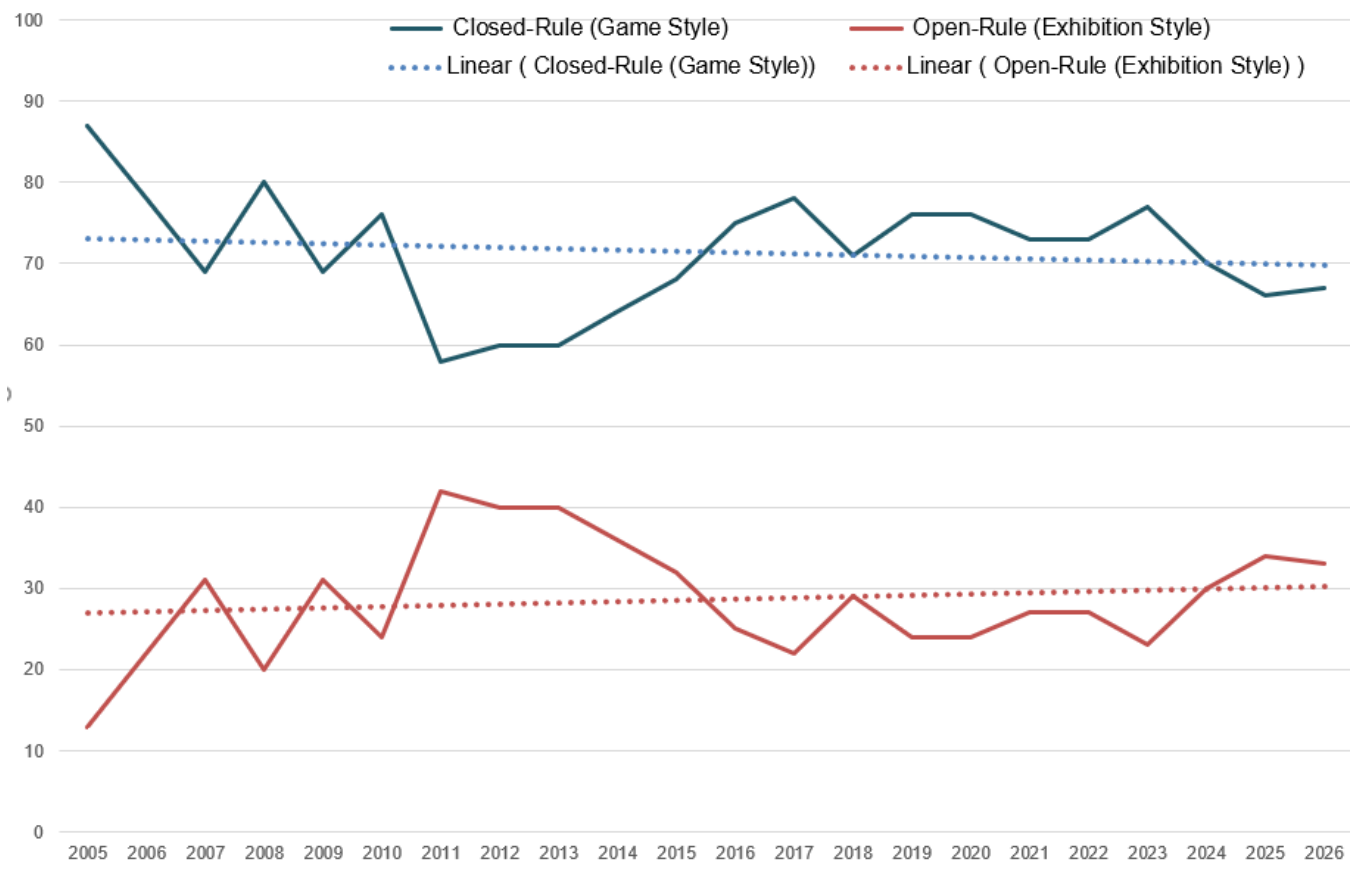

Fig. 2. Percentages of Robofest closed-rule track (Game style) teams and open-ended track (Exhibition style) teams since 2005

### *B. Competition Age Group*

Fig. 3 shows the ratio of Robofest participants by age group since 2005. The Middle School group includes grades 6–8, while the High School group encompasses grades 9–12. Although standard entry begins at Grade 5, Robofest accommodates younger elementary students via an official age-waiver protocol. Longitudinal participation data indicate a steady upward trend in enrollment among students below Grade 5, as shown at the bottom of Fig. 3.

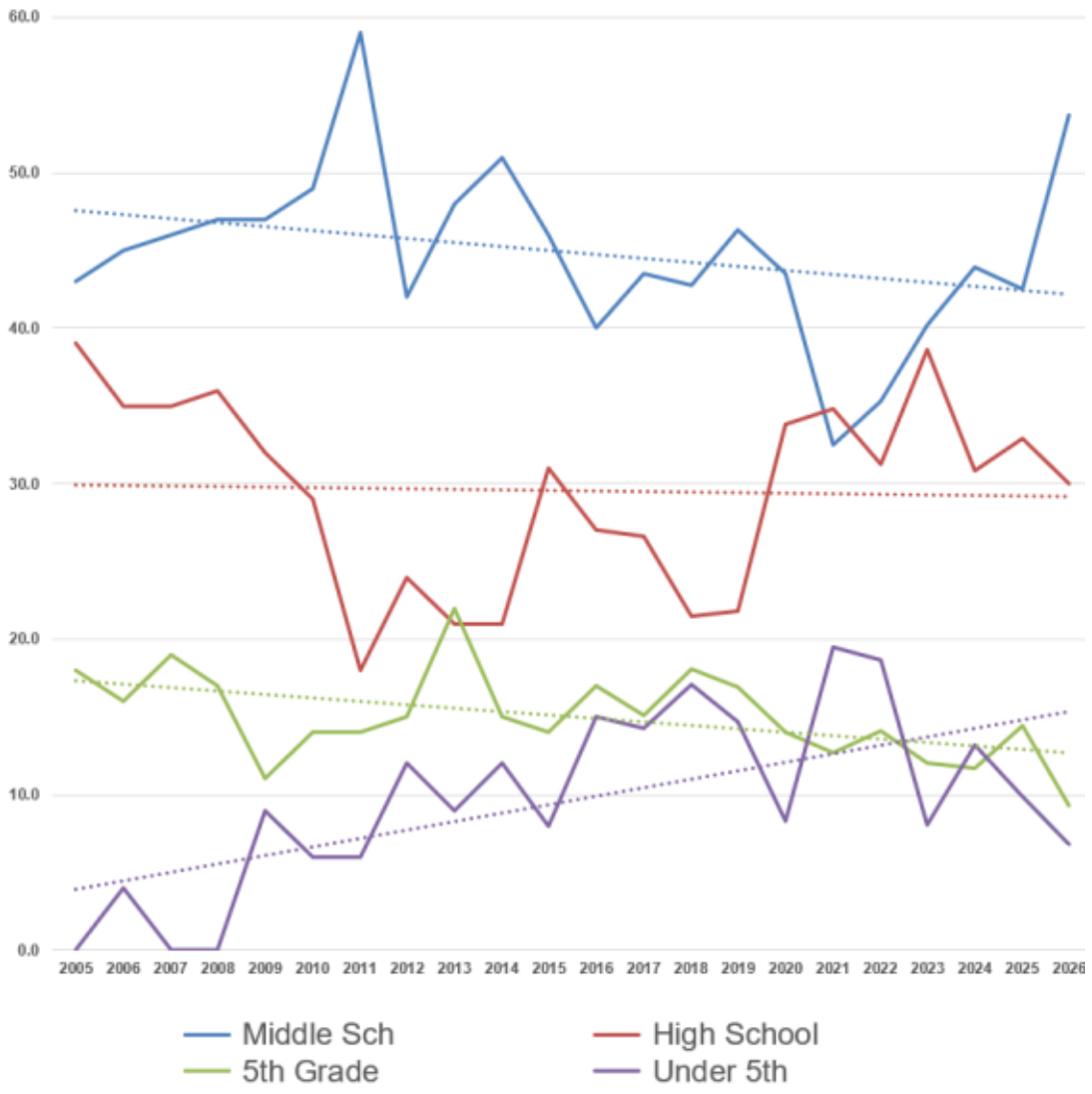

Fig. 3. Percentage of Robofest participants by age group since 2005.

### *C. Gender*

Gender ratios are shown in Fig. 4. On average, 74% of participants were male and 26% were female. According to data compiled by the National Center for Education Statistics (NCES) [12], women earn approximately 23% of undergraduate degrees in computer science and 24% to 26% of degrees in engineering. These figures suggest that Robofest has potential to recruit more female students, particularly through interdisciplinary, arts-focused categories such as RoboParade and RoboArts. The response option "Other / Choose not to answer" was introduced in 2024.

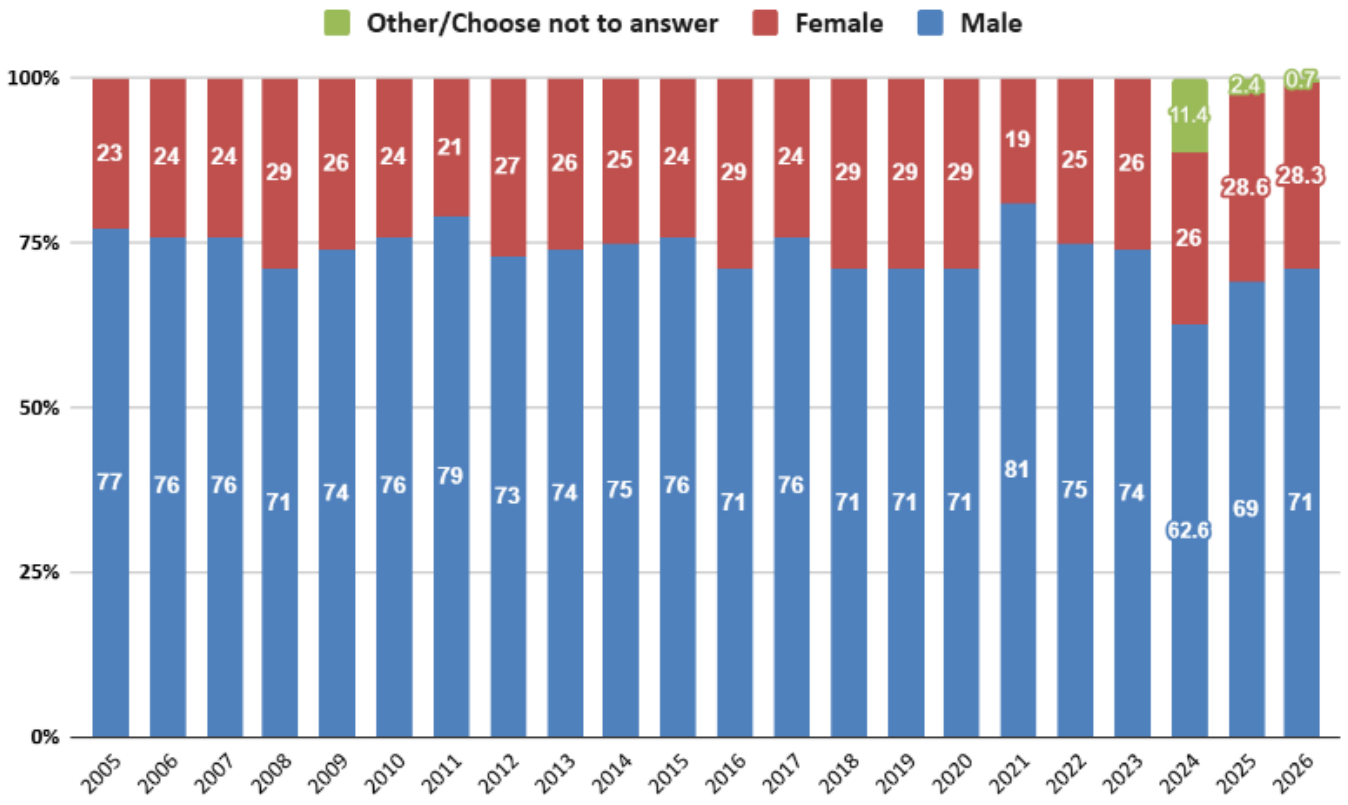

Fig. 4. Percentage of Robofest students by gender since 2005

### *D. Robotics Platforms*

Robofest distinguishes itself through an open-robotics hardware philosophy that permits any robotic platform across most categories. Fig. 5 shows the percentage of robotics hardware platforms used each year since 2007. LEGO-based products (RCX, NXT, EV3, and SPIKE Prime) dominated team selections until recently. However, we have observed increased platform diversity in recent years. Other platforms used throughout Robofest's 27-year history include BASIC Stamp, I-ROBO, Boe-Bot, Handy Board, L2Bot, VEX, VEX IQ, Arduino, Raspberry PI, and custom, made-from-scratch architectures. These data demonstrate that the Robofest framework can adapt to major technological shifts.

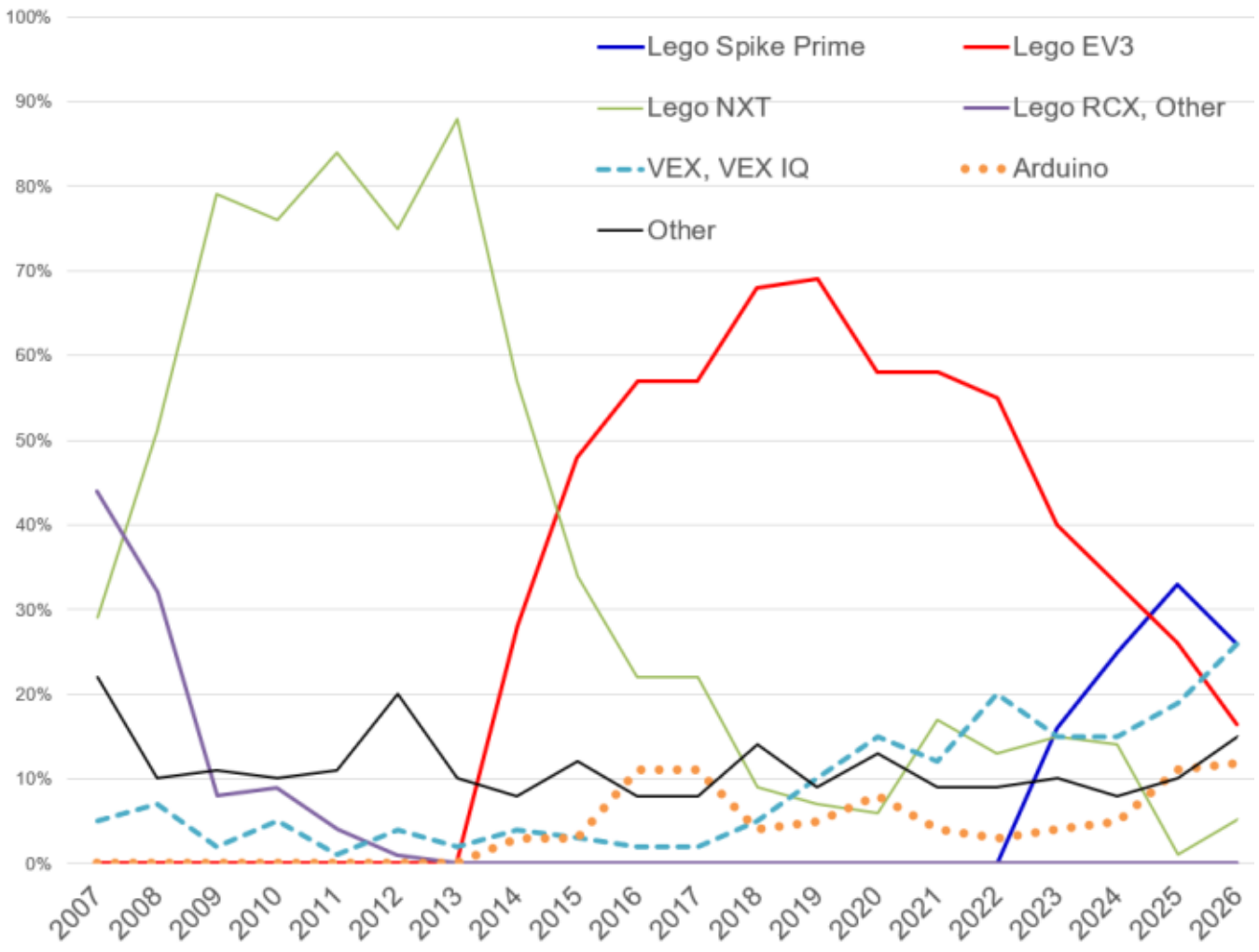

Fig. 5. Percentage of robotics hardware platforms used each year since 2007

### *E. Programming Languages*

Fully autonomous Robofest remains focused on engaging student contestants in STEM through computer programming and real-time testing in physical environments. Allowing teams to use their preferred programming language is a cornerstone feature of Robofest. Fig. 6 illustrates the distribution of programming languages used by teams since 2004. Block-based visual programming languages have been a popular choice among teams since the competition's inception. National Instruments’ LabVIEW-based tools—such as RoboLab, NXT-G, and EV3 Software—dominated team selections until recently. Scratch-like programming environments and Python have gained rapid popularity since 2023 (see the blue and orange- dashed lines in Fig. 6). In 2026, student teams continue to utilize a diverse array of programming languages. Scratch-like VEXcode was the most popular (22%), followed by EV3 Software and Scratch (16% each). Python usage increased to 14%, while "Other C" languages totaled 12%. Historically in 27 years, a wide variety of programming environments have been employed: (1) Scratch-like: RCX Code, Robot Mesh, VEXcode, Icon Blocks, and Word Blocks; (2) LabVIEW-based: RoboLab, NXT-G, and EV3 Software; (3) C-like: NQC, C#, C, C++, EasyC, Interactive C (IC), RobotC, Arduino Sketch C, and NXC; (4) Java and leJOS Java; (5) Python and MicroPython; and (6) PBASIC for BASIC Stamp. Robofest provides opportunities for students to learn industry-standard programming languages, preparing them for future professional career paths as they demonstrate advanced technical skills and continuous growth in STEM and Computer Science.

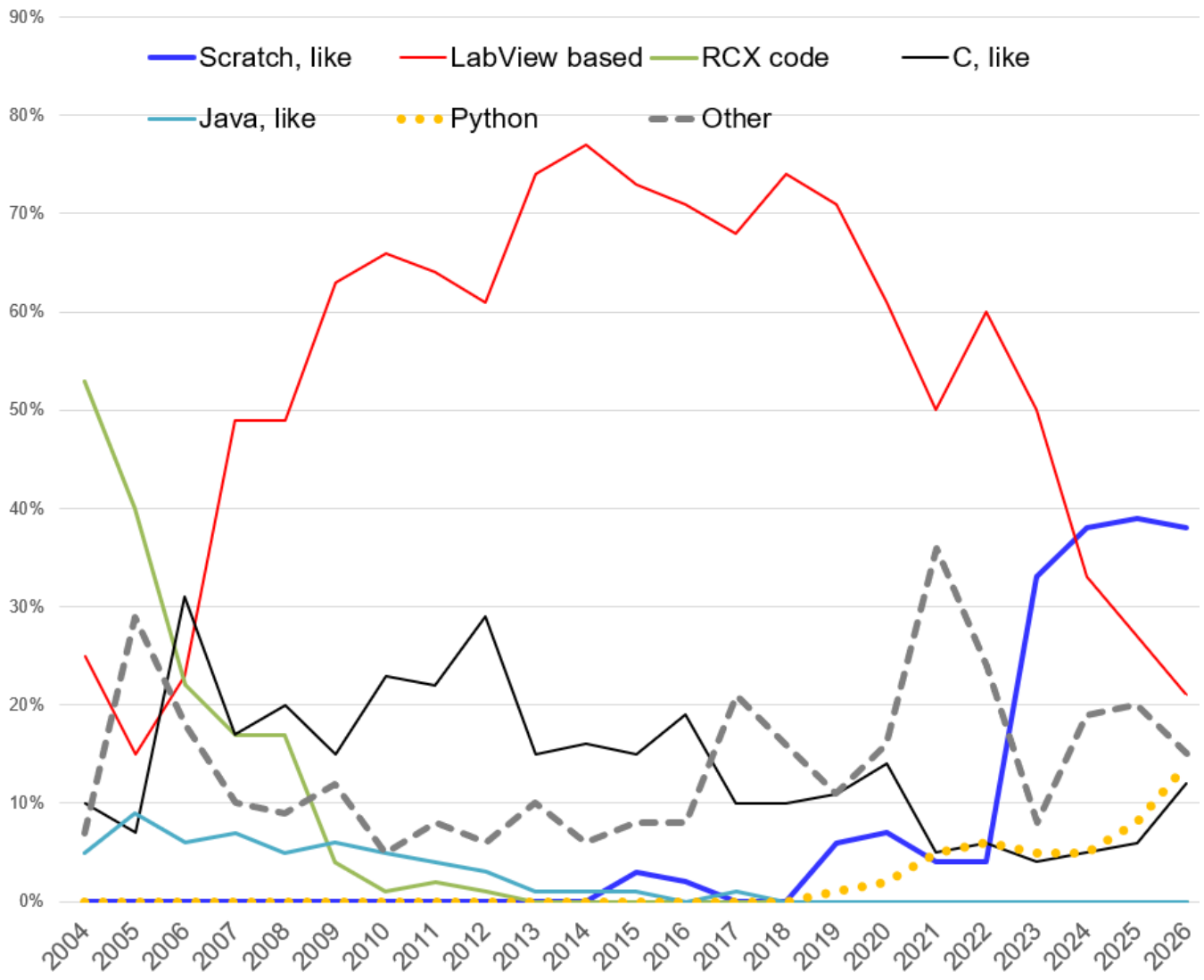

Fig. 6. Percentage of programming languages used each year since 2004

## III. LONGITUDINAL PROGRAM ASSESSMENT

Program assessment data are collected anonymously through pre- and post-competition student surveys. Upon completing online team registration, coaches and teachers receive a pre-survey link via an automated system email. Following the World Championship at the end of the season, the same survey questions are distributed to students through their coaches and teachers to evaluate learning outcomes and program impact. Additionally, annual program evaluations incorporate team registration system data, competition scoring results, and judges’ rubrics. Because survey responses were anonymous, pre- and post-survey samples were not individually matched.

### *A. STEM class Likert scale*

Fig. 7 illustrates the longitudinal percentage of participating students reporting positive attitudes (Likert) toward STEM coursework, comparing pre- and post-survey responses annually from 2015 to 2026. In 2026, 81.3% of pre-survey respondents and 94.5% of post-survey respondents reported positive attitudes toward STEM classes.

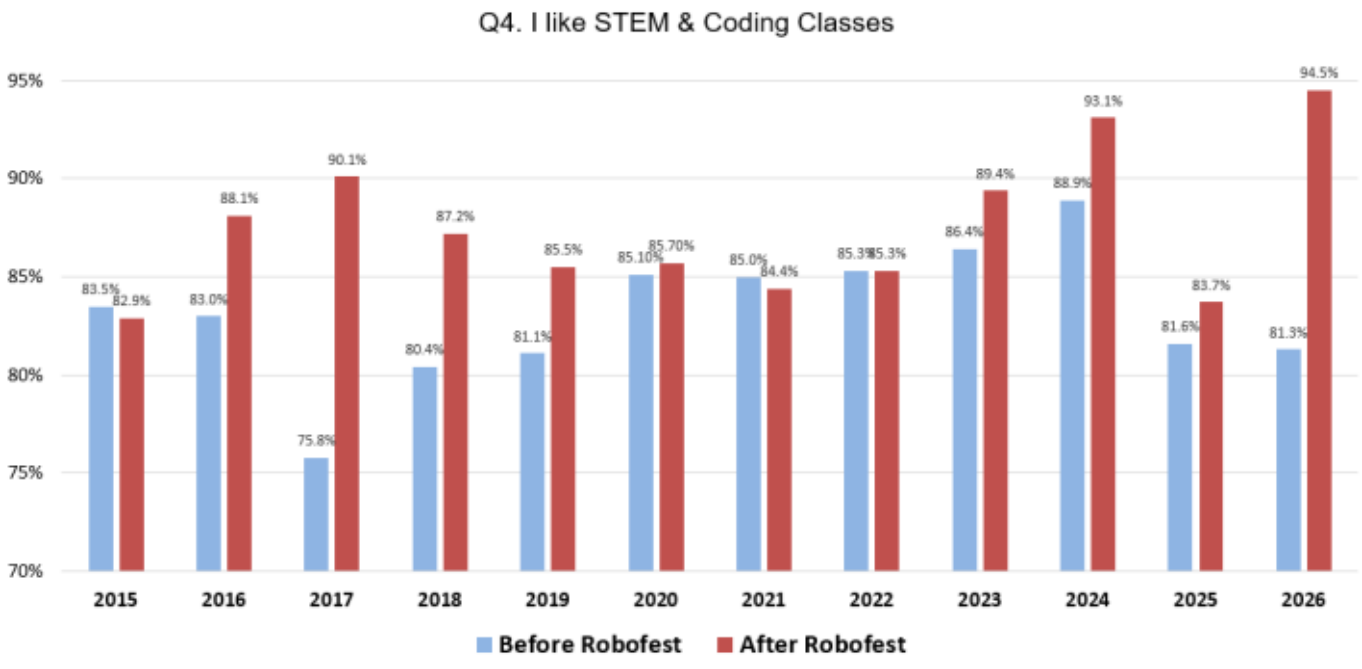

Fig. 7. Pre & Post STEM Likert percentages, In 2026, pre- survey sample size was 80. Post-survey size was 55.

Fig. 8 shows the difference between pre- and post-survey STEM-class Likert responses. It shows comparison of STEM class interest trends. The order 2 polynomial trendline (dashed orange line) shows good recovery after the pandemic years (2020-2022).

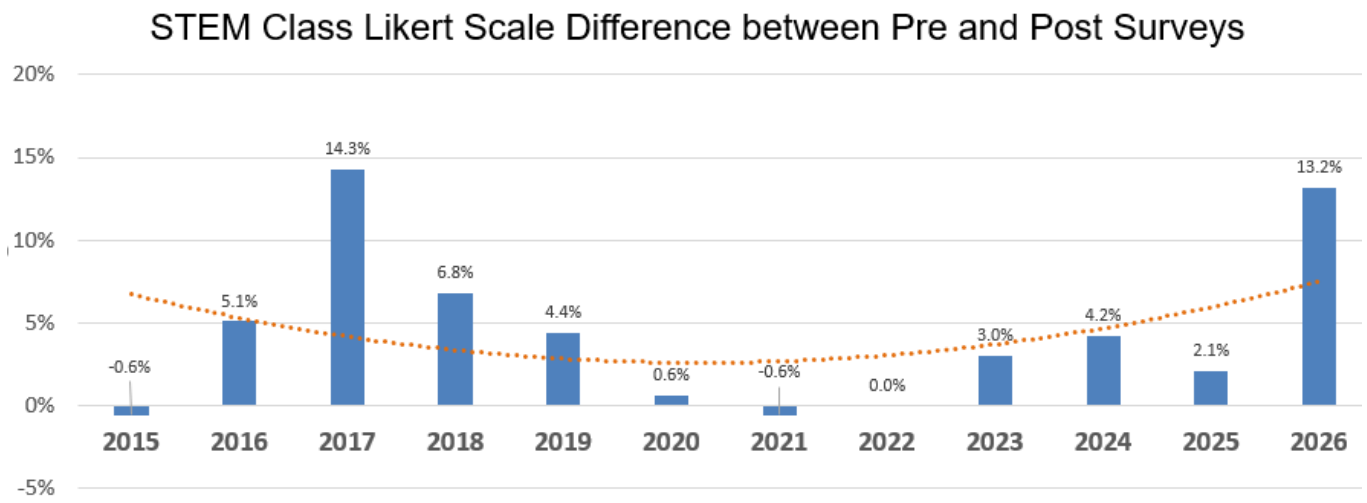

Fig. 8. Pre & Post STEM Likert scale difference changes since 2015

### *B. STEM Career Interest Likert Scale*

Fig. 9 illustrates the longitudinal percentage of participating students reporting positive attitudes toward pursuing STEM majors and professional STEM careers, comparing pre- and post-survey responses annually from 2015 to 2026.

Fig. 10 illustrates the pre- to post-survey percentage differences in student STEM career interest across all evaluated years. Prior to the pandemic (2015–2020), post-survey STEM career interest exceeded pre-survey levels from 2015–2020. However, during and immediately following the pandemic, this trend experienced a visible decline, marked by negative net differences in several subsequent years. A linear trendline (dashed line in Fig. 10) reflects an overall downward trajectory, despite a 2.8 percentage-point pre–post difference in 2026.

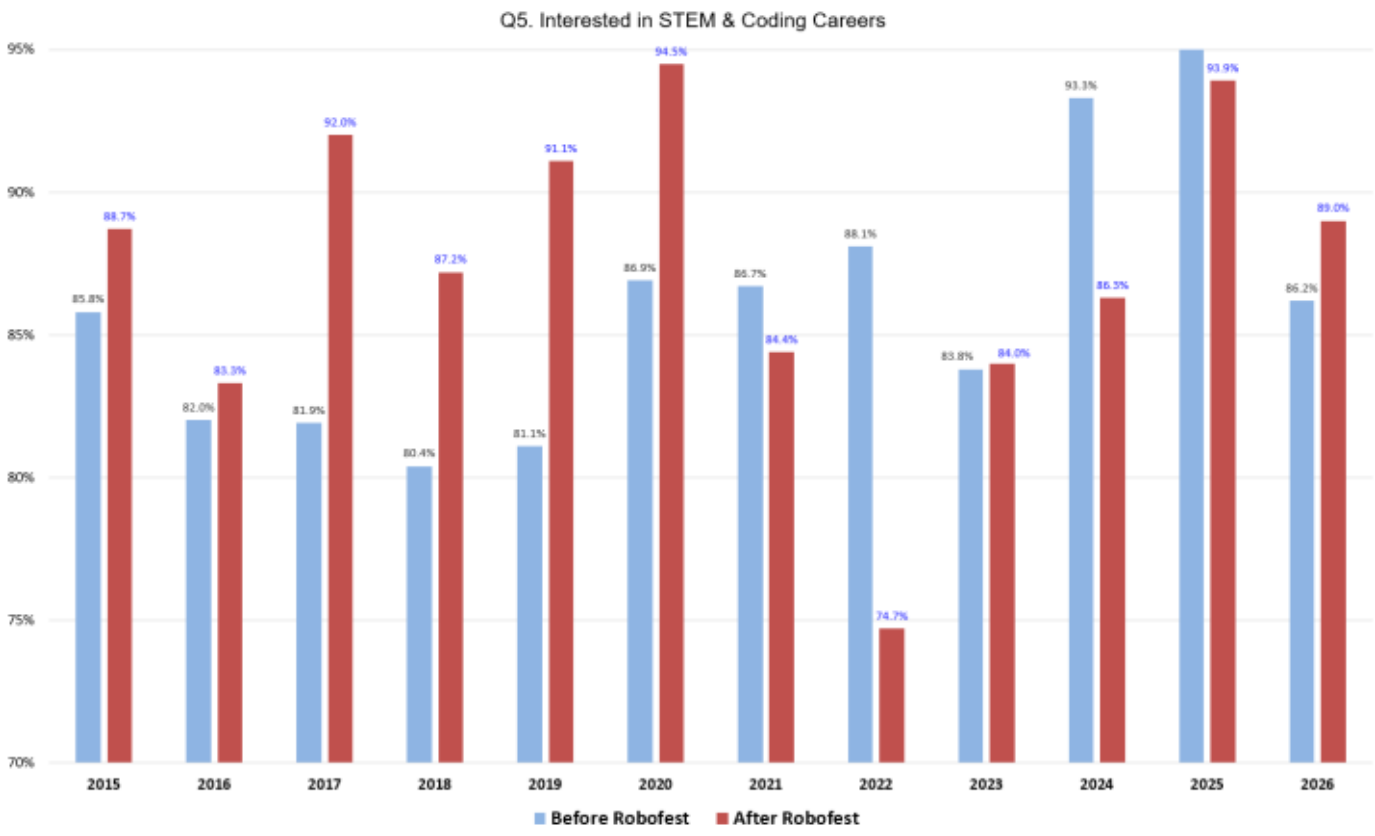

Fig. 9. Pre & Post STEM Career Likert percentages since 2015. In 2026, pre-survey sample size was 80. Post-survey size was 55.

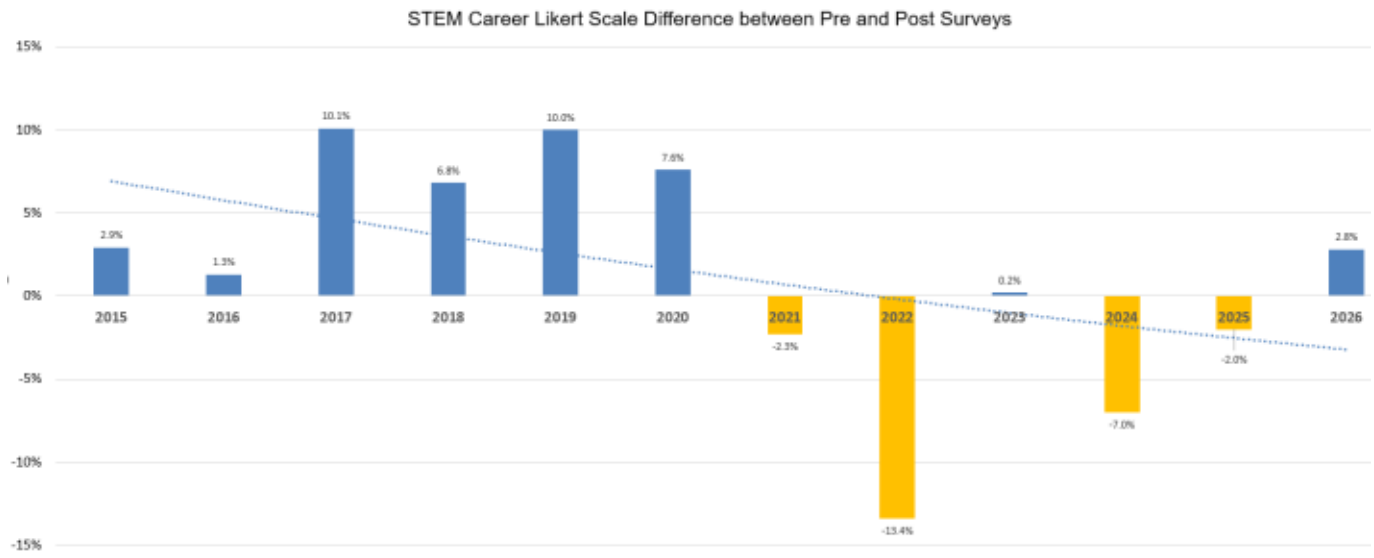

Fig. 10. Pre–post Likert differences in STEM career-interest responses since 2015

### *C. Overall Program Assessment*

As mentioned in Section I, Robofest’s mission statement [10] has the following three main goals:

A) **STEM Interest**: Generate excitement and interest in STEM among young people

B) **Core Skills**: Develop essential soft skills such as problem solving, critical thinking, creativity, and teamwork (leadership & communication)

C) **STEM Readiness**: Prepare students to excel in higher education and technological careers

Our methodology for overall program assessment is conducted as follows. We annually collect the data presented in the "Criteria" column of Table I for summative program mission assessment across each academic year. These evaluation data are obtained from team registration data in the Robofest Management System (RMS) database, official competition scoresheets, and student, coach, and volunteer surveys. The quantitative evaluations for the 2026 performance metrics (listed in the "Outcome" column) are shown in the "Evaluation" column of Table I. We then map these metrics to our three core mission goals, determining the success rate of metrics associated with each goal. The comprehensive evaluation of the 2025–2026 Robofest academic year relative to its core goals is detailed in Table II under the "Target Achievement" column.

TABLE I. EVALUATION OF 2026 YEAR QUANTIFIABLE CRITERIA

| M # | Criteria | Goal | Outcome | Evaluation |
| --- | --- | --- | --- | --- |
| 1) | Total number of registered teams | ≥ 500 | 736 | Successful |
| 2) | Team dropout (no show) rate | < 5% | 13.26% | Unsuccessful |
| 3) | % of Game teams with over 60% scores | ≥ 30% | 31.15% | Successful |
| 4) | % of Exhibition style teams with over 3.0 | ≥ 50% | 97.37% | Successful |
| 5) | % of Game teams that solved unknown ending task | ≥ 35% | 28.42% | Unsuccessful |
| 6) | Overall coach & volunteer satisfaction rate | ≥ 80% | 90.1% | Successful |
| 7) | % of US Game teams that tried 2nd Chance before the World Championship | ≥ 15% | 4.4% | Unsuccessful |
| 8) | % of US Game teams that improved scores on average in the 2nd chance competition. Video submission teams included. | ≥ 60% | 25% | Unsuccessful |
| 9) | % of students who indicate that Robofest experience helped them learn more about STEM | ≥ 80% | 80.1% | Successful |
| 10) | Pre–post difference in students reporting positive attitudes toward STEM classes | ≥ 2% | 13.2% | Successful |
| 11) | Pre–post difference in students reporting STEM career interest | ≥ 2% | 2.8% | Successful |
| 12) | Percentage of coaches who indicated that Robofest experience helped students in learning STEM & coding skills | ≥ 70% | 88.4% | Successful |
| 13) | Percentage of coaches who indicated that Robofest experience helped students in enhancing science | ≥ 70% | 51.9% | Unsuccessful |
| 14) | Percentage of coaches who indicated that Robofest experience helped students in enhancing mathematics | ≥ 70% | 55.8% | Unsuccessful |
| 15) | Percentage of coaches who indicated that Robofest experience helped students in enhancing problem solving skills | ≥ 70% | 88.5% | Successful |
| 16) | Percentage of coaches who indicated that Robofest experience helped students in enhancing creativity | ≥ 70% | 82.7% | Successful |
| 17) | Percentage of coaches who indicated that Robofest experience helped students in enhancing teamwork & communication skills | ≥ 70% | 82.7% | Successful |
| 18) | RoboParade correct speed display | ≥ 60% | 20% | Unsuccessful |
| 19) | RoboParade speed math exam passed | ≥ 60% | 81% | Successful |
| 20) | Judging RoboParade Round 2 survivors | ≥ 80% | 80% | Successful |

TABLE II. OVERALL 2026 EVALUATION BASED ON ANALYSIS OF MISSION GOALS AND METRICS (TABLE I)

| Goal | Metrics used to measure the success of the goal | Metrics Successfully achieved | Target Achievement |
| --- | --- | --- | --- |
| **A)** | 1), 2), 4), 6), 7), 10), 11) | 1), 4), 6), 10), 11) | 71% (5/7) |
| **B)** | 4), 15), 16), 17) | 4), 15), 16), 17) | 100% (4/4) |
| **C)** | 3), 4), 5), 8), 9), 10), 11), 12), 13), 14), 18), 19), 20) | 3), 4), 9), 10), 11), 12), 19), 20) | 62% (8/13) |

Fig. 11 presents the summative program assessment results from 2019 to 2026 using the evaluation methodology described above. All predefined Goal B metrics (Core Skills) met their annual thresholds across the evaluated years. However, trends for Goal A (STEM interest) and Goal C (STEM readiness) demonstrate ongoing variability, standing at 71% and 62% respectively in 2026. The surveys were anonymous and pre/post responses were not individually matched. Accordingly, reported differences represent respondent-group differences rather than individual learning gains. Voluntary participation and year-to-year changes in respondent composition may also introduce selection bias. These metrics highlight the imperative to further stimulate student STEM engagement and ensure participants acquire the technical competencies required for post-secondary education and technology careers. Next Section IV outlines a future competition framework incorporating AI technologies to revitalize STEM interest and address the less-consistent STEM career-interest outcomes.

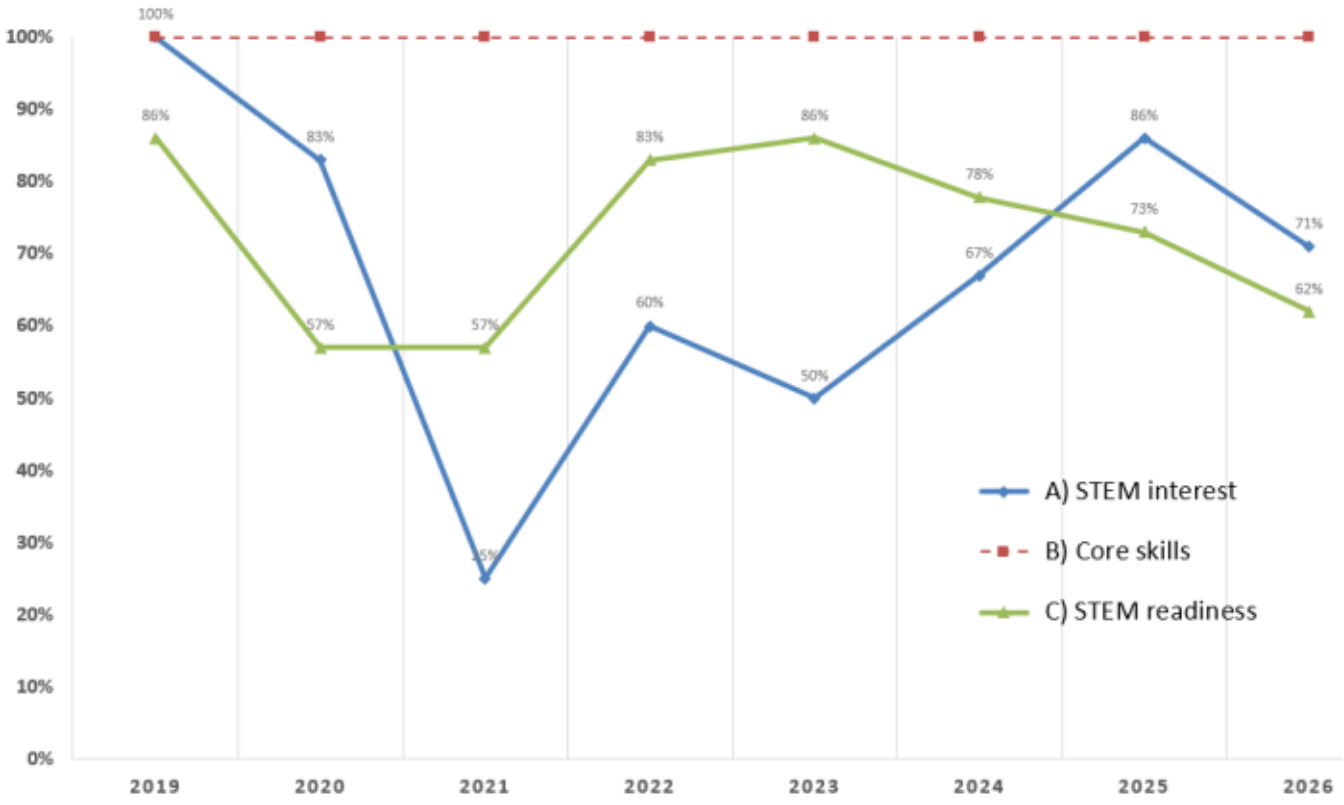

Fig. 11. Summative program assessment results since 2019

## IV. PROPOSED FRAMEWORK FOR INTEGRATING AI

As indicated by the program assessment data presented in Section III-C, Mission Goals A (STEM Interest) and C (STEM Readiness) were not fully achieved. To address these gaps and align the competition structure, we propose a strategic framework incorporating AI technologies. This initiative relies on three core implementation strategies:

- **Next-Generation Autonomous Robotics Platforms:** Introduce competition categories incorporating advanced platforms, such as autonomous aerial drones and bipedal humanoids, to elevate student engagement through hands-on, embodied AI [22] experiences.
- **Expanded Computer Vision (CV) Integration:** Mandate vision-based perception tasks within new competition categories and progressively integrate them into existing tracks, leveraging CV as a primary, practical application of real-time edge AI [24] and host-based AI.
- **Ethical and Responsible AI Guidelines:** Establish formal policy guidelines for the safe, ethical, responsible, and trustworthy use of Generative AI tools in student learning, software development, and competition preparation.

### *A. AI-Integrated Competition Framework*

In the fixed-rule competition track, we are creating two new categories. First, "DroneQuest" utilizes small indoor drones equipped with forward-facing and downward-facing cameras, allowing host computer connectivity for AI vision processing.

Second, "BipedQuest" incorporates low-cost, open-platform bipedal robots—such as the Microduck platform [13]—equipped with visual sensors to demonstrate embodied physical AI. Featuring onboard edge-computing hardware, these platforms execute pre-trained neural networks and control up to 15 actuators entirely on-device to navigate, manipulate objects, and react to dynamic environments using predefined policies. Students develop control software using Python scripts that leverage pretrained policy models to execute competition tasks. To train custom behaviors, students can utilize host computers to run physics simulations (via MuJoCo) [14][15] and deep reinforcement learning pipelines before deploying trained models to the physical robot, learning industry-standard simulation-to-real (sim-to-real) [23] workflows.

Building on the success of the 2026 pilot traffic sign recognition challenge [17], the Vision Centric Challenge (VCC) [16] will continue to emphasize training, fine-tuning, and integrating pre-trained vision-language models to recognize dynamic target objects displayed on a digital monitor. Under this framework, autonomous systems must infer the object class and audibly pronounce the identified traffic sign name via an integrated speaker output.

The VEX IQ AI Vision Sensor [18] is a new addition to the robotics education field, providing powerful object detection capabilities using edge AI models. The sensor contains its own integrated camera and specialized microchip that handles the heavy lifting of running pre-trained AI classification models, object detection, color detection, and AprilTag recognition. Instead of streaming raw, high-resolution video to the VEX IQ computer for processing, the sensor performs the detection locally and simply sends processed object data (such as object type, coordinates, and size) back to the brain via a cable. This sensor is a true, textbook example of edge AI and elevates robotics potential both in the classroom and on the competition field. Similar affordable AI vision sensors include the Pixy2 CMUcam5 [20] and DFRobot HuskyLens [19]. Rules for Game and Unknown Mission Challenge (UMC) competitions change annually. We will design rules to encourage the use of on-board AI vision sensors mentioned above.

Table III summarizes our plan for fixed-rule competitions, incorporating two new categories. Fig. 12 illustrates the difficulty level alongside the level of mathematics and science focus for all competition categories—including the newly introduced tracks—within the fixed-rule track.

TABLE III. PLAN FOR ROBOFEST CLOSED-RULE COMPETITIONS

| | Difficulty Level | Arts ↔ Math & Science | **CV / AI use** | Host Connection |
| --- | --- | --- | --- | --- |
| DroneQuest | Advanced | Math & Science focused | **required** | Allowed |
| BipedQuest | Advanced | | **required** | Not Allowed during competition |
| Vcc | Advanced | | **required** | Allowed |
| Game | Intermediate | | Allowed | Not allowed |
| UMC | Intermediate | | not needed | Not allowed |
| BottleSumo | Beginner | | Allowed | Not allowed |

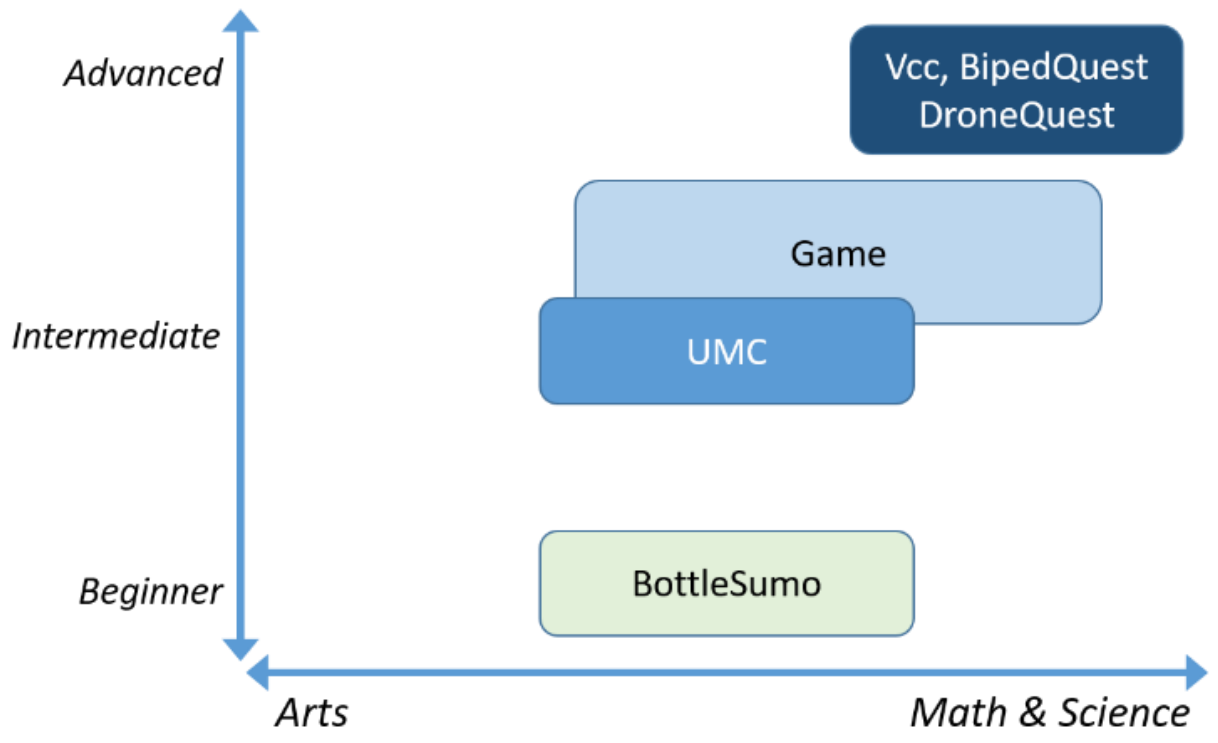

Fig. 12. Difficulty level and Math & Science level of fixed-rule competitions

The open-ended rules track invites and encourages the use of AI. For example, AI vision sensors can be integrated into students' projects nicely. Vision-Language-Action (VLA) model [21] concepts can also be a valuable AI technology to consider in this track. A VLA model is a type of artificial intelligence that takes what a robot sees and hears, then directly turns those inputs into physical robot movements.

Table IV summarizes our plan for open-ended competition categories. Fig. 13 shows the difficulty level and Arts, Math & Science use level for 4 creative Exhibition style categories. We will update judging rubrics and guideline to give more points if AI was employed successfully. We will also announce suggested research themes for the Science Exhibition in such a way that the use of AI can be beneficial.

TABLE IV. PLAN FOR ROBOFEST OPEN-RULE COMPETITIONS

| | Difficulty Level | Arts - STEM | **CV / AI use** | Host Connection |
| --- | --- | --- | --- | --- |
| Exhibition | Intermediate-Advanced | STEM | **Highly recommended** | Allowed |
| RoboMED | Intermediate-Advanced | STEM | **Highly recommended** | Allowed |
| RoboArts | Intermediate-Advanced | Art & STEM | **Highly recommended** | Allowed |
| RoboParade | Beginner | Art & STEM | Not needed | Not allowed |

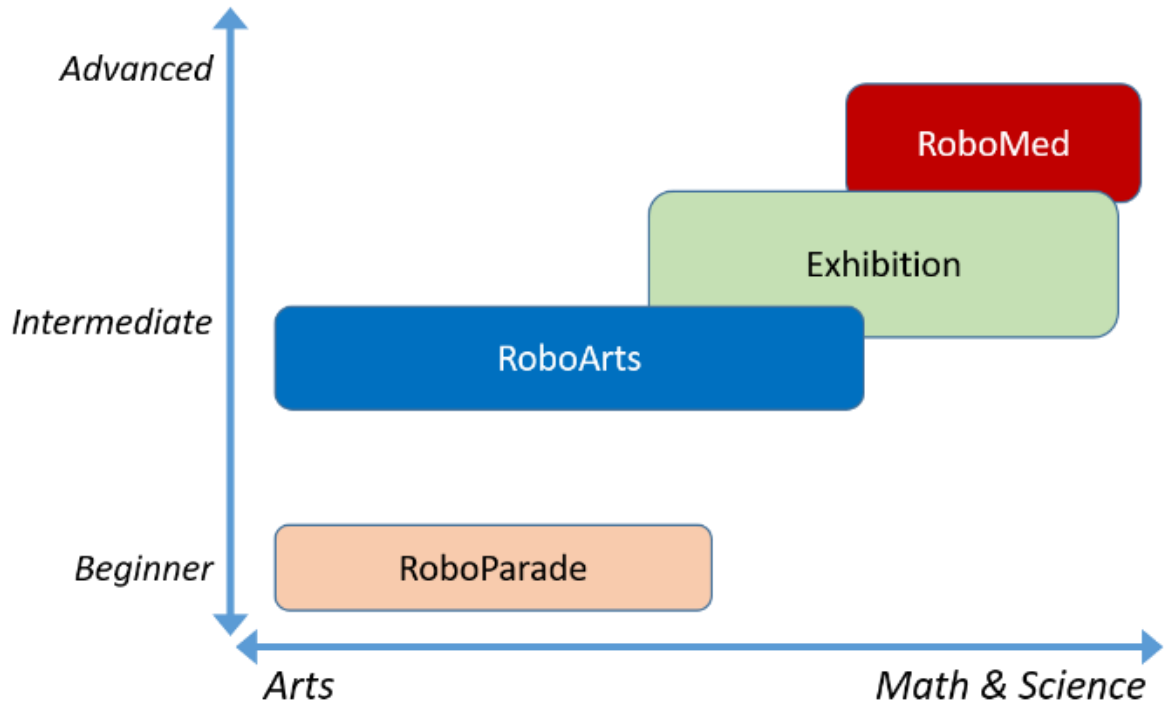

Fig. 13. Difficulty level and Math & Science level of open-ended competitions

### *B. Guidelines for AI Tool Usage in Pre-College Robotics Competitions*

In May 2026, we conducted a survey (N=52) to assess how pre-college students utilize Generative AI (GenAI) tools—such as ChatGPT, Claude, GitHub Copilot, Gemini, and Cursor—to assist with code development for Robofest competition tasks. This exploratory survey provides a program-specific baseline rather than a population-level estimate of youth GenAI adoption. As shown in Fig. 14, a majority of teams (63.5%) did not use GenAI tools, relying entirely on traditional manual programming. However, 36.5% incorporated GenAI to varying degrees, ranging from concept explanation (21.2%) to code generation and debugging.

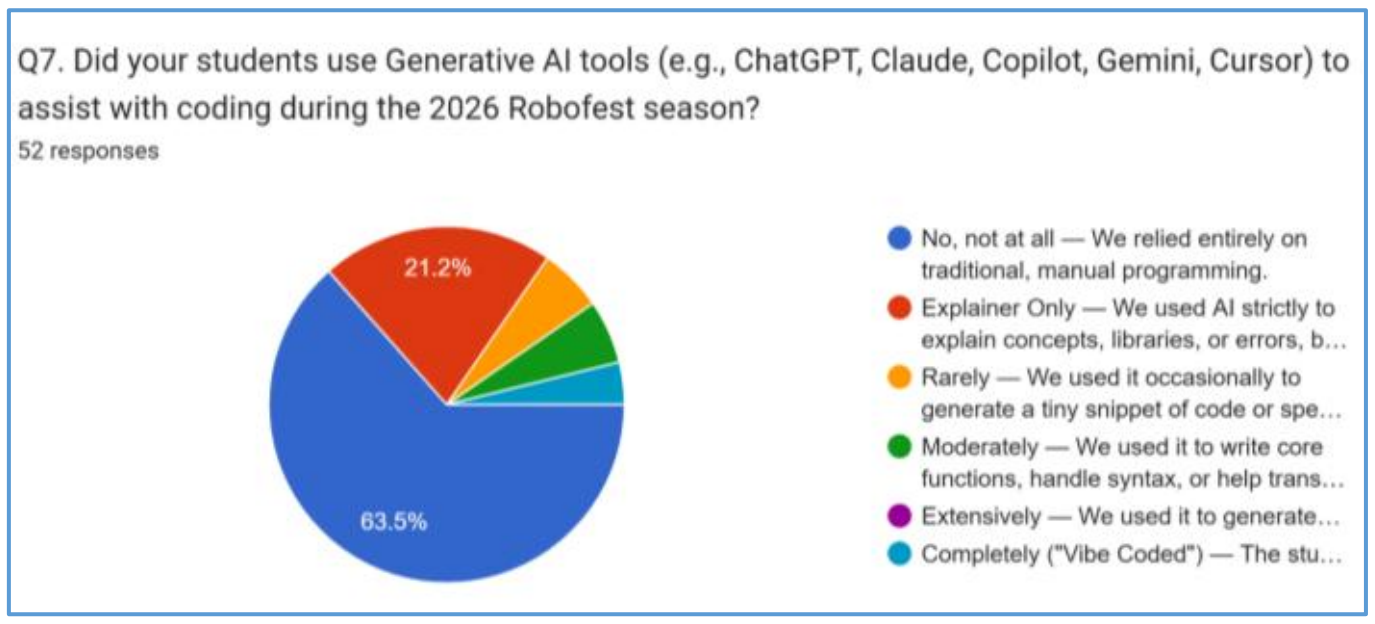

Fig. 14. A survey question and responses on generative AI use in Robofest competition

As the adoption of AI assistance in STEM education accelerates, establish proactive guidelines to safeguard learning outcomes, ethical boundaries, and authentic project ownership. To prepare pre-college students for the emerging era of embodied AI, we propose the following initiatives for future Robofest seasons:

- **Providing More Technical AI Workshops** in both online and in-person formats to teach students how to use various AI technologies in autonomous robotics projects. The lessons clearly show the difference between traditional programming and advanced Generative AI (GenAI) techniques. Hands-on activities include using pre-trained AI models, Edge AI sensors, embodied AI, Vision-Language-Action (VLA) models, and sim-to-real transfer tools and methods.

- **Documentation and Authentic Ownership:** Mandate formal AI-usage disclosures within project documentation. Teams must detail how AI tools influenced code generation, debugging, and system design. Evaluation rubrics—particularly for Exhibition-style categories—will incorporate these disclosures to assess true student comprehension and technical mastery.

- **Ethical AI Curriculum:** Develop mandatory online modules for all registered participants. These courses will cover safe, ethical, responsible, and trustworthy AI integration specifically tailored for pre-college autonomous robotics competitions.

- **Data Collection and Tracking on Youth AI Adoption and Educational Outcomes**: Robofest will extend its data collection using surveys, code reviews, and reviewing scoring rubrics to track AI usage alongside student learning metrics. This empirical research measures technical autonomy and problem-solving growth, helping establish baseline youth AI literacy and evidence-based policies that safeguard authentic STEM education.

## V. SUMMARY AND CONCLUSION

The 27-year-old 100% autonomous Robofest program has grown to attract over 2,500 students worldwide annually. Across the evaluated years, all predefined program-level metrics associated with Goal B met their annual success thresholds in areas including critical thinking, creativity, and teamwork. Furthermore, post-competition survey results show that over 80% of participants report positive attitudes toward STEM coursework. We identify the following five durable program design principles:

- 100% Full Autonomy**:** Eliminates human teleoperation, requiring robots to act independently on the field, preparing students for the AI era.
- Strict Student Ownership: Mandates that students handle all design, construction, programming, and debugging without direct adult assistance.
- Open Hardware & Software Independence: Permits any combination of robotics platforms and programming environments.
- Unknown Tasks and Factors in Game style competitions: Introduces real-time challenge parameters on competition day to test genuine adaptability to verify students’ knowledge and learned skills.
- Balanced Dual-Track for wider student population: Combines constrained, fixed-rule challenges with open-ended invention categories.

However, we recognize that there is room to improve less-consistent STEM interest and readiness indicators based on our overall program assessment and in light of the rapid technological advances driven by AI. Therefore, Robofest is expanding its curriculum to incorporate modern AI. Key updates include:

- Advanced Embodied AI Platforms: Adding new fixed-rule categories such as DroneQuest (aerial vision) and BipedQuest (humanoid dynamics using pretrained AI models and/or sim-to-real reinforcement learning)
- Mandating computer vision with AI in DroneQuest, BipedQuest and the Vision Centric Challenge (VCC)
- Encouraging the use of low-cost edge AI sensors in most competition categories

- Responsible AI Literacy: Establishing student AI-usage disclosure logs
- Robofest will develop ethical AI learning modules and technical AI workshops to ensure authentic project ownership.

## Acknowledgment

We thank all the students, teachers/coaches, judges, and volunteers who participated in and helped with Robofest since 1999. We would like to thank IEEE SEM and Region 4 for sponsoring IEEE participation medals since 2004.